\pdfoutput=1 %

\documentclass[letterpaper, 10 pt, conference]{ieeeconf}  %

\IEEEoverridecommandlockouts                              %
\usepackage{times}          %
\usepackage{graphicx}       %
\usepackage{amsmath}
\usepackage{amssymb}
\usepackage{booktabs}
\usepackage{array}        %
\usepackage{textcomp}
\usepackage{url}
\usepackage{cite}         %
\usepackage{tikz}          %
\usepackage{graphicx}

\usepackage{pgfplots}      %
\pgfplotsset{compat=1.17}
\usepgfplotslibrary{statistics}  %
\usetikzlibrary{patterns,positioning,arrows.meta,calc,fit,shapes.geometric}  %

\newcommand{\pS}{\pi_{\mathrm{S}}}
\newcommand{\pL}{\pi_{\mathrm{L}}}
\newcommand{\pMone}{\pi_{\mathrm{M1}}}   %
\newcommand{\pMtwo}{\pi_{\mathrm{M2}}}   %

\title{\LARGE \bf
HuGEM: A Humanoid Manipulation Dataset \\ with Paired Goal- and
Execution-Level Instructions
}

\author{Yeongjae Choi$^{\dagger1}$,
Woo-han Yun$^{\dagger1,2}$,
Jaeho Shin$^{2}$,
Jaehong Kim$^{1}$,
and ByungOk Han$^{\ast1,2}$%
\thanks{This work has been submitted to the IEEE for possible publication.
        Copyright may be transferred without notice, after which this version
        may no longer be accessible.}%
\thanks{$^{1}$ETRI (Electronics and Telecommunications Research Institute), Republic of Korea.}%
\thanks{$^{2}$UST (University of Science and Technology), Republic of Korea.}%
\thanks{$^{\dagger}$Yeongjae Choi and Woo-han Yun contributed
        equally to this work and share first authorship.}%
\thanks{$^{\ast}$Corresponding author: ByungOk Han\newline
        ({\tt byungok.han@etri.re.kr}).}%
\thanks{This research was supported by the National Research Council of Science
        \& Technology (NST) grant by the Korea government (MSIT) (No.~GTL25041-000, 50\%) and Electronics and Telecommunications Research Institute (ETRI) (26ZB1100, Core Technology Research for Embodied Self-Improving Artificial Intelligence System and Robotics, 50\%).}%
}

\begin{document}

\maketitle
\thispagestyle{empty}
\pagestyle{empty}

\begin{abstract}
Natural-language instructions for robot manipulation can vary in behavioral
specificity, from specifying only a task goal to additionally describing
execution details such as hand choice or handover.
This raises two questions: how well does a policy transfer across
instruction granularities, and how reliably does it follow specified
execution details?
We introduce HuGEM, a real-world humanoid manipulation dataset containing
33{,}365 demonstrations across four task families.
Each demonstrated behavior is paired with a goal-level instruction and a
more specific execution-level instruction, allowing instruction granularity
to vary without changing the underlying behavior.
Using HuGEM, we construct a controlled real-robot benchmark that evaluates
both changes in instruction granularity between training and evaluation and
the ability to follow different execution details while keeping the task
goal fixed.
Our experiments show that task success can change substantially when the
instruction granularity differs between training and evaluation.
More importantly, policies trained with both granularities remain highly
successful across instruction types, yet are less reliable at following
specified execution details, highlighting an important distinction between
task completion and instruction following.
HuGEM will be publicly available at \url{https://scholarchoi-yjchoi.github.io/HuGEM/}.

\end{abstract}

\section{INTRODUCTION}
\label{sec:intro}

Natural language is becoming an increasingly important interface for general-purpose robot control~\cite{tellex2020,lynch2021,saycan,rt1}.
Recent advances in large-scale robot learning and vision-language-action (VLA) models have enabled robots to perform a growing range of manipulation tasks from natural-language instructions~\cite{rt2,openvla,pi0,groot}.
A user can specify a desired goal without programming the sequence of motor actions needed to achieve it. 
As robot capabilities grow, however, successful task completion is no longer the only question~\cite{finevla,liberoplus,icbench,steer}.
The same goal can often be achieved through multiple valid behaviors~\cite{diffusionpolicy,bet}, and a robot may reach the correct outcome while
acting differently from what the user intended~\cite{finevla,steer}.
This raises a fundamental question for language-conditioned robot learning: \emph{When a robot successfully completes a commanded task, does it actually follow the execution specified by the instruction?}

\begin{table*}[t]
  \caption{Representative datasets along the instruction-granularity axis.}
  \label{tab:datasets}
  \centering
  \scriptsize
  \setlength{\tabcolsep}{2pt}
  \begin{tabular}{@{}>{\raggedright\arraybackslash}p{2.0cm}>{\raggedright\arraybackslash}p{3.1cm}rr%
                  >{\raggedright\arraybackslash}p{3.3cm}>{\raggedright\arraybackslash}p{3.0cm}%
                  >{\raggedright\arraybackslash}p{2.6cm}@{}}
    \toprule
    \textbf{Dataset} & \textbf{Embodiment (hands)} & \textbf{Episodes} & \textbf{Hours}
      & \textbf{Language per episode} & \textbf{Execution factors in language}
      & \textbf{Real-robot eval. across granularities} \\
    \midrule
    \textbf{HuGEM (ours)} & Unitree G1 + BrainCo dexterous hands; native
      & 33{,}365 & 76.5 & goal-level (16) + execution-level (88 variants), paired, human-annotated
      & hand, handover, source region, target side
      & \checkmark\ core $3 \times 2$ matrix + additional-budget ablation \\
    Humanoid Everyday~\cite{humanoideveryday} & Unitree G1 + Dex3-1; H1 + Inspire; native
      & 10.3k & N/R (3.0M frames) & task-level (260 tasks) & -- & -- \\
    Fourier ActionNet~\cite{actionnet} & Fourier GR-1/GR-2 + 6-/12-DoF hands; native
      & 30k+ & $\sim$140 & one instruction per episode & -- & -- \\
    RoboMIND~\cite{robomind} & Franka, UR5e, AgileX, Tien Kung humanoid (dexterous hand;
      15{,}187 ep.); native
      & 107k & 305.5 & task-level; frame-level captions for 10k ep. & -- & -- \\
    AgiBot World~\cite{agibot} & AgiBot G1, gripper or 6-DoF dexterous hand; native
      & 1.0M & 2{,}976.4 & task-level + sub-step & -- & -- \\
    FineVLA-Data~\cite{finevla} & 10 existing datasets; relabeled (VLM + human)
      & 47{,}159 & N/R & goal + 10-dim process-level, paired
      & active actor, initial/final configuration, contact, trajectory, \ldots
      & \checkmark\ raw vs.\ fine-grained (Cobot Magic dual-arm) \\
    DROID~\cite{droid} & Franka + Robotiq gripper; native
      & 76k & 350 & goal, $\le$3 crowd-sourced per episode & -- & -- \\
    \bottomrule
  \end{tabular}

  \vspace{2pt}
  \begin{minipage}{\textwidth}
    \footnotesize
    \textit{Note:} N/R: not reported. ``Native'' denotes demonstrations
    collected directly on the listed robot embodiment rather than relabeled
    from existing datasets.
  \end{minipage}

\end{table*}%
\begin{figure}[!t]
    \centering
    \includegraphics[width=\columnwidth]{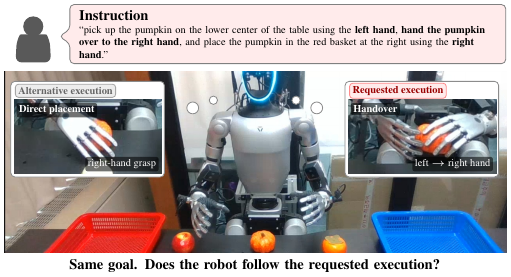}
    \caption{Conceptual graphical abstract of execution-level controllability in HuGEM. For the same task goal, an execution-level instruction specifies the requested hand and whether a handover should occur. The robot may have several task-successful execution alternatives, so HuGEM evaluates whether the requested execution is realized in addition to task success. The
  insets are frames of two separate rollouts of the same scene under the direct-placement and handover instructions; the thought bubbles are schematic.}
    \label{fig:ga}
  \end{figure}
Consider the command ``place the apple in the basket.'' 
The object and the desired goal are clear, but much of the execution is left unspecified. 
The robot may grasp the apple with either hand, approach it from different positions, transfer it between hands or not, and use either hand for the final placement. 
A more specific instruction can explicitly state these choices, for example by specifying the source region, the initial grasping hand, the handover direction, the target side, and the final placing hand. 
We refer to the level of behavioral specificity expressed in an instruction as \emph{instruction granularity}. 
A goal-level instruction primarily specifies \emph{what} should be achieved, whereas an execution-level instruction additionally specifies \emph{how} the task should be performed. 
The distinction is therefore not merely one of sentence length, but of the behavioral constraints represented in language.

This distinction is particularly relevant for humanoid manipulation. 
A bimanual robot can often realize the same task goal through multiple combinations of grasping hand, handover, and final action. 
These alternatives are not necessarily failures: several of them may successfully achieve the same
goal.
Yet they are behaviorally different, and only some may match the user's request. 
As a result, task success alone can hide whether the language conditioned the execution or whether the policy simply followed a preferred behavioral strategy. 
Studying language-conditioned humanoid control therefore requires not only asking whether the commanded goal was reached, but also whether the behavioral choices expressed in the instruction were actually
realized.

Large-scale language-conditioned robot datasets have substantially expanded the experience available for robot learning. 
Open X-Embodiment~\cite{oxe}, DROID~\cite{droid}, RoboMIND~\cite{robomind}, and AgiBot World~\cite{agibot} collectively increase coverage across tasks, scenes, and embodiments, while recent datasets further extend large-scale collection to humanoid and dexterous manipulation~\cite{humanoideveryday,actionnet,robocoin}.
These efforts have been essential for learning more general robot policies and for studying transfer across increasingly diverse robot experiences.
Their primary emphasis, however, is on breadth and scale.
Language is typically associated with different tasks, demonstrations, or subtasks rather than being systematically varied while the underlying task and behavioral factors are controlled.
Table~\ref{tab:datasets} compares representative datasets along the instruction-granularity axis.

Beyond scaling robot experience, recent work has explored how language can provide more precise guidance over robot execution.
FineVLA~\cite{finevla} and STEER~\cite{steer} use fine-grained descriptions to ground execution details and improve the steerability of robot behavior, while RT-H~\cite{rth}, YAY Robot~\cite{yay}, and Hi Robot~\cite{hirobot} use intermediate, corrective, or hierarchical language to structure or adapt execution.
Because the latter works primarily introduce hierarchical or interactive language-conditioned control methods rather than datasets designed to systematically vary instruction granularity, we discuss them separately from the dataset comparison in Table~\ref{tab:datasets}.
These studies show that language can specify not only \emph{what} goal should be achieved, but also important aspects of \emph{how} it should be achieved. 
Despite this progress, the relationship between instruction specificity during training and the instructions encountered at evaluation remains less systematically understood.

This gap raises two related questions.
First, how well does a policy transfer when the instruction granularity at test time differs from that used during training?
A policy trained with execution-level descriptions may rely on details that are absent from a goal-level command, while a policy trained with goal-level instructions may not necessarily use additional execution information when it is later provided.
Second, when the same goal can be achieved through multiple valid executions, task success alone cannot determine whether the requested execution was actually realized.
A policy may complete the task successfully yet fail to change its behavior when the requested execution is changed.
These questions motivate studying \emph{cross-granularity transfer} and \emph{execution-level controllability} as distinct properties of language-conditioned robot policies.

To study these questions, we introduce \textbf{HuGEM} (\textbf{Hu}manoid \textbf{G}oal- and \textbf{E}xecution-level \textbf{M}anipulation), a real-world humanoid manipulation dataset containing 33{,}365 demonstrations collected with a Unitree G1 equipped with BrainCo Revo 2 dexterous hands. Each demonstrated behavior is paired with a goal-level instruction and a more specific execution-level
instruction. 
Using the same demonstrations, we train policies with goal-level, execution-level, or mixed instruction supervision. 
We then evaluate them with two complementary real-robot protocols. 
A \emph{cross-granularity transfer test} crosses the instruction granularity used for training and testing, while an
\emph{execution-level controllability test} keeps the scene and task goal fixed and changes only the requested execution-level details. 
This controlled design allows task completion and execution-level controllability to be examined separately.

Our contributions are as follows:
\begin{itemize}
    \item We introduce and publicly release \textbf{HuGEM}\footnote{Project page: \url{https://scholarchoi-yjchoi.github.io/HuGEM/}. Dataset: K-Humanoid Hub, \url{https://k-humanoid.ai}. Code: \url{https://github.com/scholarchoi-yjchoi/HuGEM}.}, a natively collected real-world humanoid manipulation dataset of 33{,}365 demonstrations across four task families, with each behavior paired with one of 16 goal-level instructions and one of 88 execution-level instruction variants describing the same task at different instruction granularities.

    \item We present a controlled real-robot benchmark for \textbf{instruction granularity}, combining cross-granularity transfer test with an execution-level controllability test to separately measure task success and execution-level controllability.

    \item Through extensive real-robot evaluations, we reveal a clear gap between task success and execution-level controllability: mixed-granularity policies maintain high task success under both instruction granularities, yet are substantially less reliable in following the execution details
specified by execution-level instructions.

\end{itemize}
\section{H{\normalfont u}GEM DATASET}  %

\begin{figure*}[!t]
  \centering
  \input{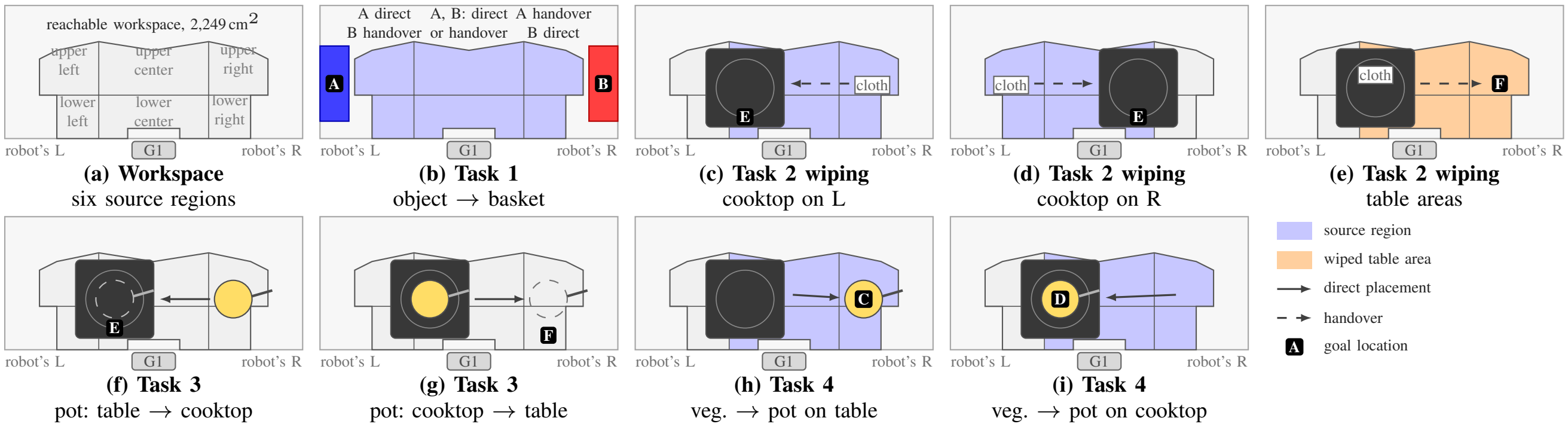}
  \caption{Workspace partition and task configurations, from the robot's viewpoint (robot at the bottom;
  schematic, not to scale). (a) The reachable tabletop workspace is partitioned into six source regions defined
  by upper/lower $\times$ left/center/right. The remaining panels show the task-specific object, target, and
  cooktop configurations used for object-to-basket placement, wiping, pot relocation, and vegetable-to-pot placement. In Task 1 (b), demonstrations use direct placement from the goal side, handover from the opposite side, and either execution from the center regions. The cooktop covers one column of the workspace and half of the center column, so
  the wiped areas of (e) and the source regions of (h), (i) are the four center/right regions opposite the
  cooktop. These layouts and Table~\ref{tab:factors} define the source region, target location, and
  task-dependent execution factors represented by the paired instructions.}
  \label{fig:layouts}
\end{figure*}

HuGEM is designed to study whether a humanoid can follow not only what to do, but also how to do it. We therefore design tasks in which the same goal can be achieved in different ways, such as using different hands or performing a handover. Each demonstration is paired with a goal-level instruction and a more detailed execution-level instruction that describes the same behavior at different levels of specificity.

\subsection{Dataset Design}
\label{sec:design}

\begin{table}[t]
  \caption{Examples of paired goal-level and execution-level instructions from the same demonstrations.}
  \label{tab:language}
  \centering
  \footnotesize
  \setlength{\tabcolsep}{2.0pt}
  \renewcommand{\arraystretch}{1.0}
  \begin{tabular}{@{}
    >{\centering\arraybackslash}p{0.09\columnwidth}
    >{\raggedright\arraybackslash}p{0.25\columnwidth}
    >{\raggedright\arraybackslash}p{0.61\columnwidth}
    @{}}
    \toprule
    \textbf{Task} & \textbf{Goal-level} & \textbf{Execution-level} \\
    \midrule

    Task 1
    & ``pick up the apple and place it in the blue basket.''
    & ``pick up the apple
      \textcolor{blue}{on the upper right of the table using the right hand},
      \textcolor{blue}{hand the apple over to the left hand},
      and place the apple in the blue basket
      \textcolor{blue}{at the left using the left hand}.'' \\

    Task 2
    & ``wipe the table.''
    & ``pick up the dishcloth
      \textcolor{blue}{on the induction cooktop at the left of the table using the left hand},
      \textcolor{blue}{hand the dishcloth over to the right hand},
      and wipe the \textcolor{blue}{lower center area}
      of the table \textcolor{blue}{using the right hand}.'' \\

    Task 3
    & ``pick up the pot and place it on the table.''
    & ``pick up the pot
      \textcolor{blue}{on the induction cooktop at the left of the table using the left hand}
      and place the pot on the
      \textcolor{blue}{right area}
      of the table \textcolor{blue}{using the left hand}.'' \\

    Task 4
    & ``pick up the cucumber and place it in the pot on the induction cooktop.''
    & ``pick up the cucumber
      \textcolor{blue}{on the lower center of the table using the right hand}
      and place the cucumber in the pot on the induction cooktop
      \textcolor{blue}{at the left using the right hand}.'' \\

    \bottomrule
  \end{tabular}
  
  \vspace{2pt}
  \begin{minipage}{\columnwidth}
    \footnotesize
    \textit{Note:} Blue text highlights execution-specific details.
  \end{minipage}
\end{table}

\begin{table*}[t]
  \caption{Layout, execution factors, and the components of the execution-level instruction variants per task family.}
  \label{tab:factors}
  \centering
  \scriptsize
  \setlength{\tabcolsep}{3pt}
  \renewcommand{\arraystretch}{1.0}  %
  \setlength{\aboverulesep}{0.2ex}\setlength{\belowrulesep}{0.4ex}  %
  \begin{tabular}{@{}>{\raggedright\arraybackslash}p{0.085\textwidth}
                  >{\raggedright\arraybackslash}p{0.2\textwidth}
                  >{\raggedright\arraybackslash}p{0.1625\textwidth}
                  >{\raggedright\arraybackslash}p{0.1625\textwidth}
                  >{\raggedright\arraybackslash}p{0.1625\textwidth}
                  >{\raggedright\arraybackslash}p{0.1625\textwidth}@{}}
    \toprule
    \textbf{Factor} & \textbf{Task 1 object $\rightarrow$ basket} & \textbf{Task 2 cooktop wiping} & \textbf{Task 2 table wiping}
      & \textbf{Task 3 pot relocation} & \textbf{Task 4 vegetable $\rightarrow$ pot} \\
    \toprule
    Layout & Fig.~\ref{fig:layouts}(b) & Fig.~\ref{fig:layouts}(c), (d) & Fig.~\ref{fig:layouts}(e)
      & Fig.~\ref{fig:layouts}(f), (g) & Fig.~\ref{fig:layouts}(h), (i) \\
    \midrule
    Object & apple, persimmon, peach / onion, cucumber, pumpkin & dishcloth & dishcloth & pot
      & onion, cucumber, pumpkin \\
    Goal & blue basket (L, A) / red basket (R, B) & top of the cooktop (E; cooktop at L or R)
      & 4 table areas opposite the cooktop (center/right, F) & cooktop (L, E) / right area of the table (F)
      & pot on cooktop (L, D) / pot on table (R, C) \\
    Source & 6 regions & 4 regions: the column opposite the cooktop and the center & on the cooktop (L)
      & right area of the table / on the cooktop (L) & 4 regions opposite the cooktop (center/right) \\
    Initial hand & hand on the goal side (direct) or opposite hand (handover); both from the center regions
      & hand opposite the cooktop & left & left or right & right \\
    Handover & only when starting with the opposite hand & always & always & none & none \\
    Final hand & hand on the goal side & hand on the cooktop side & right & same as initial & right \\
    \midrule
    Varied factors & object (6), source region/initial hand combinations (8 = 4 side regions $\times$ 1 hand
      + 2 center regions $\times$ 2 hands) & cooktop side (2), source region (4) & wiped area (4)
      & direction (2), initial hand (2) & object (3), pot position (2), source region (4) \\
    Execution-level variants & $6 \times 8 = 48$ & $2 \times 4 = 8$ & 4 & $2 \times 2 = 4$ & $3 \times 2 \times 4 = 24$ \\
    \bottomrule
  \end{tabular}
  
  \vspace{2pt}
  \begin{minipage}{\textwidth}
    \footnotesize
    \textit{Note:} Regions refer to the six source regions in Fig.~2(a);
L/R are from the robot's viewpoint.
  \end{minipage}
\end{table*}

\begin{figure*}[t]
  \centering
  \input{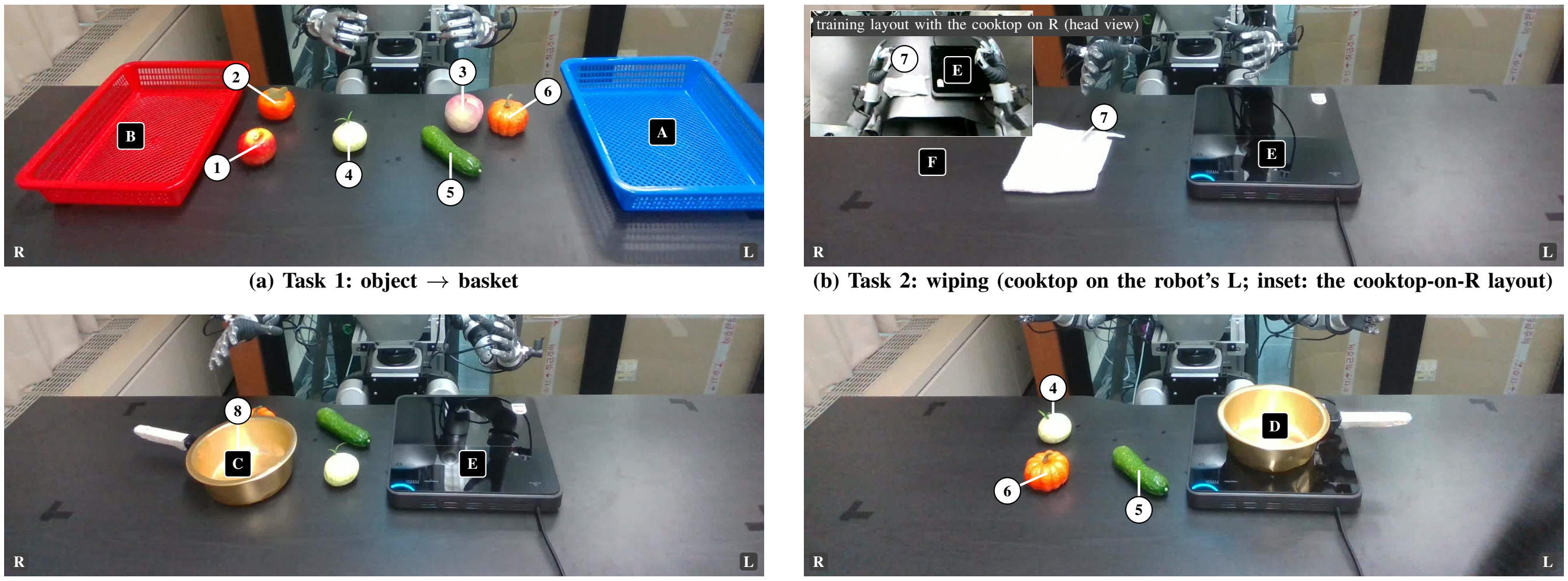}
  \vspace{-5mm}
  \caption{The eight objects and six goal locations. Initial configurations of the four tasks, taken from
  the first frames of real-robot evaluation videos recorded by a fixed camera facing the robot; L/R denote
  the robot's left/right. Objects: 1 apple, 2 persimmon, 3 peach, 4 onion, 5 cucumber, 6 pumpkin,
  7 dishcloth, 8 pot. Goal locations: A blue basket (L), B red basket (R), C pot on the table (R), D pot on
  the cooktop (L), E top of the cooktop, F table surface. The main photo of (b) has the cooktop on the
  robot's left; the inset is the robot's head view of a training demonstration in which the cooktop is placed
  on the right side of the table.}
  \label{fig:scenes}
\end{figure*}

HuGEM focuses on real-world upper-body bimanual manipulation with a
dexterous humanoid robot. The robot uses both arms and two dexterous
hands, while the lower body, waist, and head remain fixed. We consider
four tabletop task families: object-to-basket placement, wiping, pot
relocation, and vegetable-to-pot placement.
The tasks are designed so that the same task goal can be achieved in
different ways. Depending on the task, we systematically vary where the
object starts, which hand is used, whether a handover occurs, and where
the object is finally placed or used. The reachable tabletop workspace is
divided into predefined regions that can be described using spatial language, and the task layouts are organized so
that these variations can be systematically controlled and repeated across
demonstrations. Fig.~\ref{fig:layouts} summarizes the workspace
partition and task configurations used in HuGEM.
A key design principle of HuGEM is that language should specify not only
what goal the robot should achieve, but also how the task should be
performed. We therefore structure the dataset so that meaningful
differences in robot behavior can be explicitly represented in language.

\subsection{Goal- and Execution-Level Instructions}
\label{sec:taxonomy}

Each demonstration in HuGEM is paired with two instructions that describe
the same behavior at different levels of specificity. A goal-level
instruction specifies what the robot should accomplish, while an
execution-level instruction additionally specifies how the task should be
performed. Table~\ref{tab:language} shows representative pairs for the
four task families.
The information added in the execution-level instruction depends on
the task. For object-to-basket placement, it specifies where the object
starts, which hand picks it up, whether a handover occurs, and which hand
places it in the target basket. 
For wiping, it specifies where the cloth
starts, which hand picks it up, whether a handover occurs, which area is wiped, and which hand performs the wiping. 
For pot relocation, it specifies where the pot starts, which
hand moves it, and where it is placed. For vegetable-to-pot placement, it
specifies the vegetable's starting region, the hand used, and the
location of the target pot. Table~\ref{tab:factors} summarizes
the information included for each task family and the resulting
instruction variants.

The goal-level instructions intentionally omit these details, allowing
different ways of performing the task to share the same instruction. In
contrast, the execution-level instructions reflect the demonstrated
behavior more closely by specifying the aspects of the motion that
distinguish one valid behavior from another. Across the four task
families, HuGEM contains 16 goal-level instructions and 88 execution-level
instruction variants: 48 for object-to-basket placement, 12 for wiping,
4 for pot relocation, and 24 for vegetable-to-pot placement.

\subsection{Dataset Collection}

We collect demonstrations by teleoperating a Unitree G1 humanoid equipped
with two BrainCo Revo 2 dexterous hands using the open-source
\texttt{xr\_teleoperate} framework (v1.5)~\cite{xrteleop}.
An Apple Vision Pro provides the robot's head-camera view and tracks the
demonstrator's wrist poses and hand keypoints.
The wrist poses are mapped to the robot arms through real-time inverse
kinematics~\cite{xrteleop}, while the hand keypoints are mapped to the
dexterous hands through dex-retargeting~\cite{anyteleop}.
During teleoperation, only the two 7-DoF arms and two 6-DoF hands are
actively controlled, for a total of 26 joints; the lower body, waist, and
head remain fixed.

Each demonstration starts from a predefined task configuration and ends
when the task is successfully completed.
We store each demonstration as a single episode containing 26-dimensional
joint states and actions at 60\,Hz, together with four $640 \times 480$
RGB views at 30\,Hz: two head-camera views and one wrist-camera view from
each arm.
The state consists of measured absolute joint positions, and the action
consists of commanded absolute joint targets.
All released data are stored in the LeRobotDataset v3.0
format~\cite{lerobot,lerobotv3}.
To preserve the 60\,Hz control stream, the 30\,Hz image stream is
duplicated during conversion.
Consequently, the timestamps in the released dataset span twice the
actual collection duration; all durations reported in this paper use the
actual collection time.

\subsection{Dataset Statistics}
\label{sec:stats}

As shown in Table~\ref{tab:composition}, HuGEM contains 33{,}365
demonstrations across four task families, with 16 goal-level instructions
and 88 execution-level instructions. 
The dataset comprises 76.5 hours of real-world manipulation data,
with robot state and action recorded at 60\,Hz and RGB images at 30\,Hz.
Overall, 13{,}667
demonstrations (41.0\%) include a handover, and 20{,}222 (60.6\%) begin
with a right-hand grasp. In addition, 1{,}648 demonstrations (4.9\%)
contain recovery behavior, in which the demonstrator recovers from an
unsuccessful intermediate action and continues the task to successful
completion. These episodes provide examples of corrective behavior that
can help a policy learn to recover from execution errors rather than only
imitating nominal task executions.
All demonstrations terminate in successful task completion.

\begin{table}[t]
   
  \caption{Dataset statistics by task family}
  \label{tab:composition}
  \centering
  \footnotesize
  \setlength{\tabcolsep}{3pt}
  \begin{tabular}{@{}lrrrrr@{}}
    \toprule
    \textbf{Task family} & \textbf{Goal-lv.} & \textbf{Exec.-lv.} & \textbf{Demos.} & \textbf{Hrs.} & \textbf{Sec./demo} \\
    \midrule
    Task 1: object $\rightarrow$ basket & 6 & 48 & 12{,}037 & 25.4 &  7.6 \\
    Task 2: wiping                      & 2 & 12 &  6{,}685 & 29.8 & 16.0 \\
    Task 3: pot relocation              & 2 &  4 &  5{,}304 &  9.1 &  6.2 \\
    Task 4: vegetable $\rightarrow$ pot & 6 & 24 &  9{,}339 & 12.2 &  4.7 \\
    \midrule
    \textbf{Total} & \textbf{16} & \textbf{88} & \textbf{33{,}365} & \textbf{76.5} & \textbf{8.2} \\
    \bottomrule
  \end{tabular}
\end{table}

\section{BENCHMARK}
\label{sec:benchmark}

\begin{figure*}[t]
  \centering
  \input{figures/fig-suites.tex}
  \caption{Real-robot evaluation examples. (a) Cross-granularity transfer: each configuration is evaluated with paired goal- and execution-level instructions, with up to three attempts and manual resets. (b) Execution-level controllability: the same Task-1 configuration is evaluated with direct-placement and handover instructions. Frames show \(\pi_{M1}\) rollouts; instructions are verbatim from the evaluation protocol.}
  \vspace{-5mm}
  \label{fig:suites}
\end{figure*}

We construct a real-robot benchmark to evaluate language-conditioned policies trained on HuGEM.
The benchmark consists of two complementary tests: \textit{cross-granularity transfer} and \textit{execution-level controllability}.
The first examines whether task success is maintained when the instruction granularity at evaluation differs from that used during training.
The second examines whether a policy adapts its behavior to changes in the requested execution-level details while the physical setup and task goal remain fixed.
Throughout the benchmark, a \emph{configuration} refers to the task-specific physical setup used for evaluation, including the relevant objects, their placements, and target locations.
Because the objects are manually placed by a human before each attempt, their poses cannot be reproduced exactly even when the same prescribed configuration is used.
To reduce sensitivity to these small setup variations, each policy is given up to three attempts for each instruction.
After an unsuccessful attempt, the objects are manually restored to the prescribed configuration before the next attempt.
The evaluation is counted as successful if the task is completed in any of the three attempts.
The same procedure is applied to all policies and instructions.

\subsection{Cross-Granularity Transfer Test}
\label{sec:cross-test}

The cross-granularity transfer test evaluates how task success changes when the instruction granularity at evaluation differs from that used during training.
As shown in Fig.~\ref{fig:suites}(a), the test comprises 40 predefined configurations, with 10 configurations from each of the four tasks.
Each configuration is evaluated with paired goal-level and execution-level instructions that specify the same task while differing in behavioral specificity.
We compare the goal-level policy $\pS$, the execution-level policy $\pL$, and the mixed policies $\pMone$ and $\pMtwo$ described in Sec.~\ref{sec:policies}.
Each policy is evaluated on all 40 configurations under both instruction granularities.
For the goal-level and execution-level policies, this directly measures transfer to an instruction granularity different from that used during training.
The mixed policies are evaluated under the same protocol to examine whether training with both granularities supports task success under either instruction granularity.

\subsection{Execution-Level Controllability Test}
\label{sec:controllability}

The execution-level controllability test evaluates whether a policy changes its behavior according to the execution details specified in the instruction while the physical setup and task goal remain fixed.
As shown in Fig.~\ref{fig:suites}(b), the test uses 12 predefined configurations from Task 1, covering six objects and two source locations for each object.
For each configuration, we evaluate two execution-level instructions that specify the same task goal but require different executions.
One instruction requires the robot to grasp the object with the hand on the target side and place it directly into the basket.
The other requires the robot to grasp the same object with the opposite hand, transfer it to the target-side hand, and then place it into the same basket.
Thus, the object, its placement, and the target remain unchanged, while the specified initial hand and handover differ between the instructions.

We evaluate the execution-level policy $\pL$ and the mixed policies $\pMone$ and $\pMtwo$ with both execution-level instructions for every configuration.
For comparison, the goal-level policy $\pS$ and the mixed policies are also evaluated with the corresponding goal-level instruction.
Because the goal-level instruction omits the execution details that distinguish the two execution-level instructions, the same goal-level instruction is evaluated twice for each configuration, following the same evaluation protocol.
This evaluation tests whether instruction-specified execution changes produce corresponding robot behavior.

\subsection{Evaluation Metrics}
\label{sec:metrics}

We report task success rate (TSR) for both goal-level and execution-level instructions.
An evaluation is counted as successful if the policy completes the specified task within the three-attempt protocol described above.
TSR is the fraction of evaluations that are successful.
Task success alone, however, does not indicate whether the robot followed the execution details specified in an execution-level instruction.
We therefore additionally report instruction-following rate (IFR) for execution-level instructions.
An evaluation is counted as instruction-following only when the task is successfully completed and all execution details specified by the instruction are realized in the robot behavior.
The relevant execution details are task-dependent and correspond to the factors defined in Table~\ref{tab:factors}, such as the initial hand, handover, source region, and target location.

Let $\Phi_i=1$ if the $i$-th execution-level evaluation is instruction-following and $\Phi_i=0$ otherwise.
We define

\begin{equation}
    \mathrm{IFR}
    =
    \frac{1}{N_E}
    \sum_{i=1}^{N_E} \Phi_i ,
\end{equation}

where $N_E$ is the total number of execution-level evaluations.
Thus, TSR measures whether the task goal is achieved, whereas IFR additionally measures whether the execution specified in the instruction is followed.
IFR is not defined for goal-level instructions because they do not specify these execution details.
\section{EXPERIMENTAL RESULTS}
\label{sec:experiments}

We train four language-conditioned policies on HuGEM that differ in the instruction granularity used during training, and evaluate them using the real-robot benchmark described in Sec.~\ref{sec:benchmark}.
We first describe the policy construction and training setup, then report results on cross-granularity transfer and execution-level controllability.
Finally, we analyze behavioral patterns that help explain the observed differences in execution-level controllability.

\subsection{Experimental Setup}
\label{sec:policies}

\textbf{Policies.}
For each training sample and evaluation rollout, the policy is conditioned
on a single goal-level or execution-level instruction:
\begin{equation}
    a_{t:t+H-1} \sim \pi(\cdot \mid o_t, q_t, l),
    \label{eq:policy}
\end{equation}
where $o_t$ is the four-view RGB observation, $q_t$ is the 26-D joint
state at time $t$, $l$ is the language instruction, and $H$ is the
action horizon.

We train four policies that differ in how the paired goal-level and
execution-level instructions in HuGEM are used during training.
The goal-level policy $\pS$ uses the goal-level instruction for every
demonstration, whereas the execution-level policy $\pL$ uses the
execution-level instruction.
For Mixed-1$\times$ ($\pMone$), each demonstration is paired with only
one of the two instructions, with goal-level and execution-level
instructions used in approximately equal proportions.
The three policies $\pS$, $\pL$, and $\pMone$ use the same 33{,}365
demonstrations and the same number of trajectory--instruction pairs and
optimizer updates.
Thus, the robot trajectories remain unchanged, while only the
instructions paired with them differ across the three policies.
We additionally train Mixed-2$\times$ ($\pMtwo$), which uses both the
goal-level and execution-level instructions for every demonstration.
This gives 66{,}730 trajectory--instruction pairs from the same
33{,}365 demonstrations, without collecting additional robot data.
Because $\pMtwo$ uses twice as many trajectory--instruction pairs and
is trained for twice as many optimizer updates, we report it separately
from the other three policies.

\textbf{Training details.}
All four policies are initialized from the same 3B-parameter GR00T N1.7
checkpoint~\cite{groot,groot17}.
We train on four B300 GPUs with a global batch size of 512 using AdamW,
a learning rate of $7\times10^{-5}$, and a weight decay of $10^{-5}$.
The learning rate is linearly warmed up for the first 3\% of training
and then follows cosine decay.
All experiments use seed 42.
$\pS$, $\pL$, and $\pMone$ are trained for 90{,}000 steps, while
$\pMtwo$ is trained for 180{,}000 steps because its training set contains
twice as many trajectory--instruction pairs.
This gives $\pMtwo$ approximately the same number of training passes over
its training set as the other three policies.
The vision encoder and language model are frozen during training.
We train the projector, diffusion action head, and the layer normalization
that connects the vision--language features to the action head.
The action horizon is $H=16$.
Image augmentation is limited to color jitter with brightness and contrast
varied by $\pm10\%$ and saturation by $\pm5\%$.
All evaluations use the final checkpoint and are conducted with newly
executed real-robot rollouts.

\subsection{Cross-Granularity Transfer Test}

\begin{table}[t]
  \caption{Cross-granularity transfer results}
  \label{tab:cross}
  \centering
  \footnotesize
  \setlength{\tabcolsep}{2pt}
  \begin{tabular*}{\columnwidth}{@{}l@{\hspace{6pt}\extracolsep{\fill}}ccc@{}}
    \toprule
    \textbf{Training policy} & \textbf{Goal-level TSR (\%)} & \textbf{Execution-level TSR (\%)} \\
    \midrule
    
    Goal-level ($\pS$) & 92.5 & 70.0 \\
    Execution-level ($\pL$) & 27.5 & 80.0 \\
    Mixed-1$\times$ ($\pMone$) & 85.0 & 82.5 \\
    \midrule
    Mixed-2$\times$ ($\pMtwo$)$^{\dagger}$ & 95.0 & 90.0
\\%
    \bottomrule
  \end{tabular*}

  \vspace{2pt}
  \begin{minipage}{\columnwidth}
  \footnotesize
  \textit{Note:} $\dagger$ Mixed-2$\times$ uses both instructions
  for every demonstration and twice the training budget; the other
  three policies use the same training budget.
  \vspace{-8mm}
\end{minipage}
\end{table}

Table~\ref{tab:cross} shows task success under goal-level and
execution-level instructions.
The goal-level policy $\pS$ achieves 92.5\% TSR with goal-level
instructions and 70.0\% with execution-level instructions.
In contrast, the execution-level policy $\pL$ achieves 80.0\% with
execution-level instructions but only 27.5\% with goal-level
instructions.
These results show an asymmetric cross-granularity transfer:
$\pS$ retains substantial task success when additional execution
details are provided, whereas $\pL$ degrades substantially when those
details are absent.
The mixed policies are less sensitive to the instruction granularity
used at evaluation.
$\pMone$ achieves 85.0\% TSR with goal-level instructions and 82.5\%
with execution-level instructions.
$\pMtwo$ further reaches 95.0\% and 90.0\%, respectively.
However, because $\pMtwo$ uses both instructions for every
demonstration and is trained for twice as many optimizer updates, its
improvement cannot be attributed solely to the use of both instruction
granularities.

These results show that a policy can maintain high task success across
both instruction granularities.
However, task success alone does not reveal whether the policy follows
the execution details specified in an execution-level instruction.
The execution-level controllability test examines this distinction
directly by changing the specified execution details while keeping the
configuration and task goal fixed.

\subsection{Execution-Level Controllability Test}
\label{sec:matched}

\begin{table}[t]
  \caption{Execution-Level controllability results.}
  \label{tab:matched}
  \centering
  \footnotesize
  \setlength{\tabcolsep}{2pt}  %
  \begin{tabular*}{\columnwidth}{@{}l@{\hspace{6pt}\extracolsep{\fill}}ccc@{}}
    \toprule
    \textbf{Policy / test instruction} & \textbf{TSR (\%)} & \textbf{IFR (\%)} \\
    \midrule

    Execution-level ($\pL$) / Execution-level & 91.7 & 91.7 \\
    Mixed-1$\times$ ($\pMone$) / Execution-level & 95.8 & 62.5 \\
    \midrule
    Mixed-2$\times$ ($\pMtwo$)$^{\dagger}$ / Execution-level & 100.0 & 50.0 \\
    \midrule
    Goal-level ($\pS$) / Goal-level & 100.0 & -- \\
    Mixed-1$\times$ ($\pMone$) / Goal-level & 100.0 & -- \\
    Mixed-2$\times$ ($\pMtwo$)$^{\dagger}$ / Goal-level & 100.0 & --
 \\
    \bottomrule
  \end{tabular*}

  \vspace{2pt}
  \begin{minipage}{\columnwidth}
  \footnotesize
  \textit{Note:} IFR is reported only for execution-level instructions because goal-level instructions contain no execution-specific details.
  $\dagger$ Mixed-2$\times$ uses twice the training budget.
\end{minipage}
\end{table}

As described in Sec.~\ref{sec:benchmark}, the test contains 12
configurations, each evaluated with two execution-level instructions,
resulting in 24 evaluations per policy.
Table~\ref{tab:matched} compares task success and instruction following
under these instructions.
All three policies achieve high task success, but their instruction-following
performance differs substantially.
$\pL$ achieves 91.7\% TSR and 91.7\% IFR.
In contrast, $\pMone$ achieves 95.8\% TSR but only 62.5\% IFR, while
$\pMtwo$ achieves 100.0\% TSR but only 50.0\% IFR.

These results reveal a clear gap between completing the task and following
the execution details specified in the instruction.
For $\pL$, task success and instruction following remain closely aligned.
For the mixed policies, however, high task success is accompanied by
substantially lower IFR.
In particular, $\pMtwo$ achieves the highest TSR but the lowest IFR,
showing that improved task completion does not necessarily imply better
execution-level controllability.
Together with the cross-granularity results, these findings show that a
policy can achieve high task success under both instruction granularities
while still failing to reliably follow the execution details specified in
execution-level instructions.
Under goal-level instructions, $\pS$, $\pMone$, and $\pMtwo$ all achieve
100.0\% TSR.
This suggests that the configurations themselves are not difficult at the
level of task completion.
The gap observed under execution-level instructions instead reflects the
difficulty of following the specified execution details.

\begin{figure}[t]
  \centering
  \includegraphics{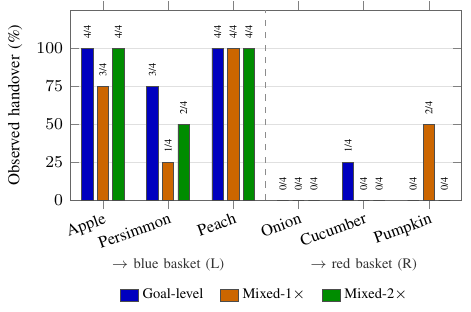}
  \vspace{-3mm}
  \caption{Handover observed under goal-level instructions in the execution-level controllability test (Task 1; 4 evaluation conditions per object). The fruits go to the blue basket on the left and the vegetables to the red basket on the right; whether a handover occurs follows from the first grasping hand and the basket side (Sec.~\ref{sec:priors}). Goal-level instructions do not specify execution details, so the observed handover rate reflects policy behavior rather than instruction-following accuracy.}
  \vspace{-5mm}
  \label{fig:priors}
\end{figure}

\subsection{Dataset Bias and Instruction Following}
\label{sec:priors}

The mixed policies show a clear \emph{right-hand bias}:
when the instruction specifies a right-hand-first grasp, $\pMone$ and
$\pMtwo$ achieve IFRs of 91.7\% and 83.3\%, respectively.
When the instruction specifies a left-hand-first grasp, their IFRs drop
to 33.3\% and 16.7\%.
In contrast, $\pL$ achieves 91.7\% IFR for both.
Thus, the mixed policies mainly fail when the instruction requires the
left hand instead of their preferred right hand.
A similar bias exists in the HuGEM training data.
Overall, 60.6\% of demonstrations start with the right hand, and all
Task~4 demonstrations start with the right hand because of the task
design.
The same tendency appears under goal-level instructions, which do not
specify the initial hand: 86.1\% of the evaluations start with a
right-hand grasp.
This suggests that the policies can learn a preferred execution from the
training distribution even when the instruction does not specify it.

Importantly, for the Task~1 demonstrations corresponding to the
configurations used in the controllability test, the two hands are
nearly balanced, with 50.9\% starting with the right hand.
Thus, balancing one task alone may not be sufficient when other parts of
the dataset contain a strong execution bias.
For reliable instruction following, \emph{execution choices should be
balanced across both the overall dataset and individual task contexts}.
Otherwise, a policy may rely on a learned behavioral bias rather than the
execution details specified in the instruction.
\section{LIMITATIONS}

This study is intentionally scoped to stationary upper-body humanoid
manipulation.
HuGEM is collected on a single Unitree G1 with the lower body, waist,
and head fixed, and the benchmark covers four tabletop task families
with predefined objects and configurations.
The present results therefore do not establish whether the observed
effects of instruction granularity extend to other robot embodiments,
whole-body or mobile manipulation, or more open-ended environments.
Our experiments also focus on a single VLA model family, GR00T N1.7.
In addition, the execution-level controllability test is conducted on
12 predefined configurations from Task~1.
Future work can examine whether the observed cross-granularity transfer
and the gap between task success and execution-level controllability
generalize across different policy architectures, robot embodiments,
and broader manipulation tasks.

\section{CONCLUSION}

We introduced HuGEM, a real-world humanoid manipulation dataset with
paired goal-level and execution-level instructions, together with a
real-robot benchmark for cross-granularity transfer and execution-level
controllability.
Our results show asymmetric transfer across instruction granularities and
a clear gap between task success and reliable instruction following.
We further observe that execution bias in the training data can be
reflected in policy behavior, highlighting the importance of balanced
execution choices for controllable language-conditioned manipulation.
We hope HuGEM provides a useful testbed for developing policies that
follow not only what to do, but also how to do it.

\section*{ACKNOWLEDGMENT}
The authors used ChatGPT (OpenAI) and Claude (Anthropic) for manuscript polishing, English translation, and code debugging. The authors reviewed, revised, and verified all AI-assisted content and take full responsibility for it.


\begin{thebibliography}{99}

\bibitem{tellex2020}
S. Tellex, N. Gopalan, H. Kress-Gazit, and C. Matuszek, ``Robots that use
language,'' \emph{Annu. Rev. Control Robot. Auton. Syst.}, vol. 3,
pp. 25--55, 2020.

\bibitem{lynch2021}
C. Lynch and P. Sermanet, ``Language conditioned imitation learning over
unstructured data,'' in \emph{Proc. Robotics: Science and Systems (RSS)}, 2021.

\bibitem{saycan}
M. Ahn \emph{et al.}, ``Do as I can, not as I say: Grounding language in
robotic affordances,'' in \emph{Proc. Conf. Robot Learning (CoRL)}, 2022.

\bibitem{rt1}
A. Brohan \emph{et al.}, ``RT-1: Robotics Transformer for real-world control at
scale,'' in \emph{Proc. Robotics: Science and Systems (RSS)}, 2023.

\bibitem{rt2}
A. Brohan \emph{et al.}, ``RT-2: Vision-language-action models transfer web
knowledge to robotic control,'' in \emph{Proc. Conf. Robot Learning (CoRL)},
2023.

\bibitem{openvla}
M. J. Kim \emph{et al.}, ``OpenVLA: An open-source vision-language-action
model,'' in \emph{Proc. Conf. Robot Learning (CoRL)}, 2024.

\bibitem{pi0}
K. Black \emph{et al.}, ``$\pi_0$: A vision-language-action flow model for
general robot control,'' in \emph{Proc. Robotics: Science and Systems (RSS)},
2025.

\bibitem{groot}
J. Bjorck \emph{et al.}, ``GR00T N1: An open foundation model for generalist
humanoid robots,'' 2025, arXiv:2503.14734.

\bibitem{finevla}
X. Hu \emph{et al.}, ``FineVLA: Fine-grained
instruction alignment for steerable vision-language-action policies,''
2026, arXiv:2605.27284.

\bibitem{liberoplus}
S. Fei \emph{et al.}, ``LIBERO-Plus: A progressive robustness benchmark for
visual-language-action models,'' in \emph{Proc. IEEE/CVF Conf. Computer Vision
and Pattern Recognition (CVPR)}, 2026.

\bibitem{icbench}
N. Zhang, B. Zhu, S. Zhou, and J. Chen, ``Restoring linguistic grounding in
VLA models via train-free attention recalibration,'' in \emph{Proc. European
Conf. Computer Vision (ECCV)}, 2026.

\bibitem{steer}
L. Smith \emph{et al.}, ``STEER: Flexible robotic manipulation via dense language grounding,''
in \emph{Proc. IEEE Int. Conf. Robotics and Automation (ICRA)}, 2025.

\bibitem{diffusionpolicy}
C. Chi \emph{et al.}, ``Diffusion Policy: Visuomotor policy learning via action
diffusion,'' in \emph{Proc. Robotics: Science and Systems (RSS)}, 2023.

\bibitem{bet}
N. M. M. Shafiullah, Z. J. Cui, A. Altanzaya, and L. Pinto, ``Behavior
Transformers: Cloning $k$ modes with one stone,'' in \emph{Proc. Advances in
Neural Information Processing Systems (NeurIPS)}, 2022.

\bibitem{oxe}
Open X-Embodiment Collaboration, ``Open X-Embodiment: Robotic learning datasets
and RT-X models,'' in \emph{Proc. IEEE Int. Conf. Robotics and Automation
(ICRA)}, 2024.

\bibitem{droid}
A. Khazatsky \emph{et al.}, ``DROID: A large-scale in-the-wild robot
manipulation dataset,'' in \emph{Proc. Robotics: Science and Systems (RSS)},
2024.

\bibitem{robomind}
K. Wu \emph{et al.}, ``RoboMIND: Benchmark on multi-embodiment intelligence
normative data for robot manipulation,'' in \emph{Proc. Robotics: Science and
Systems (RSS)}, 2025.

\bibitem{agibot}
Q. Bu \emph{et al.}, ``AgiBot World Colosseo: A large-scale manipulation
platform for scalable and intelligent embodied systems,'' in \emph{Proc.
IEEE/RSJ Int. Conf. Intelligent Robots and Systems (IROS)}, 2025.

\bibitem{humanoideveryday}
Z. Zhao \emph{et al.},
``Humanoid Everyday: A comprehensive robotic dataset for open-world humanoid manipulation,''
in \emph{Proc. IEEE Int. Conf. Robotics and Automation (ICRA)}, 2026.

\bibitem{actionnet}
Fourier ActionNet Team and Y. Mu, ``ActionNet: A dataset for dexterous bimanual manipulation,'' 2025.
Accessed: Sep. 14, 2026. [Online]. Available: \url{https://action-net.org/}

\bibitem{robocoin}
S. Wu \emph{et al.}, ``RoboCOIN: An open-sourced bimanual robotic data
collection for integrated manipulation,'' 2025, arXiv:2511.17441.

\bibitem{rth}
S. Belkhale \emph{et al.}, ``RT-H: Action hierarchies using language,'' in
\emph{Proc. Robotics: Science and Systems (RSS)}, 2024.

\bibitem{yay}
L. X. Shi \emph{et al.}, ``Yell at your robot: Improving on-the-fly from
language corrections,'' in \emph{Proc. Robotics: Science and Systems (RSS)},
2024.

\bibitem{hirobot}
L. X. Shi \emph{et al.}, ``Hi Robot: Open-ended instruction following with
hierarchical vision-language-action models,'' in \emph{Proc. Int. Conf. Machine
Learning (ICML)}, 2025.

\bibitem{xrteleop}
Unitree Robotics, ``XR-Teleoperate: An open-source teleoperation framework and
data collection toolkit for embodied intelligence,'' ver. 1.5, Dec. 29, 2025. Accessed: Sep. 14, 2026. [Online]. Available:
\url{https://github.com/unitreerobotics/xr_teleoperate/tree/v1.5}

\bibitem{anyteleop}
Y. Qin \emph{et al.},
``AnyTeleop: A general vision-based dexterous robot arm-hand teleoperation
system,'' in \emph{Proc. Robotics: Science and Systems (RSS)}, 2023.

\bibitem{lerobot}
R. Cadene \emph{et al.}, ``LeRobot: An open-source library for end-to-end robot
learning,'' in \emph{Proc. Int. Conf. Learning Representations (ICLR)}, 2026.

\bibitem{lerobotv3}
Hugging Face, ``LeRobotDataset v3.0,'' LeRobot documentation, v0.6.1, 2026. Accessed: Sep. 14, 2026.
[Online]. Available: \url{https://huggingface.co/docs/lerobot/v0.6.1/lerobot-dataset-v3}

\bibitem{groot17}
NVIDIA, ``GR00T-N1.7-3B,'' Hugging Face model card, 2026. Accessed: Sep. 14, 2026.
[Online]. Available: \url{https://huggingface.co/nvidia/GR00T-N1.7-3B}


\end{thebibliography}
\end{document}